\documentclass{article}

\usepackage[main, final]{neurips_2026}

\usepackage[utf8]{inputenc}
\usepackage[T1]{fontenc}
\usepackage{url}
\usepackage{booktabs}
\usepackage{amsfonts}
\usepackage{amssymb}
\usepackage{mathtools}
\mathtoolsset{showonlyrefs}
\usepackage{microtype}
\usepackage{graphicx}
\usepackage{subcaption}
\usepackage{xcolor}
\usepackage{hyperref}

\title{Tuning the Tuner: The Hyper-Hyperparameter Sensitivity of AutoRL}

\author{
  \textbf{Jacob Adkins, Michael Bowling\textsuperscript{1}, Adam White\textsuperscript{1}} \\
  Department of Computing Science \\
  University of Alberta \\
  Alberta Machine Intelligence Institute \\
  \textsuperscript{1} Canada CIFAR AI Chair \\
  Edmonton, AB, Canada \\
  \texttt{jadkins@ualberta.ca, mbowling@ualberta.ca, amw8@ualberta.ca}
}

\begin{document}

\maketitle

\begin{abstract}
Properly tuned hyperparameters are critical for reinforcement learning algorithms to perform well, limiting their use in real-world applications. AutoRL aims to address this by nesting the reinforcement learning problem within an outer optimization loop, where a black-box optimizer tunes the reinforcement learning algorithm's hyperparameters leaving the AutoRL algorithm's hyperparameters (hyper-hyperparameters) fixed. We provide the first empirical study of an AutoRL algorithm's sensitivity with respect to its hyper-hyperparameters. Our results demonstrate that SMAC3 with Hyperband, used to tune PPO, is sensitive to its hyper-hyperparameters, albeit less so than PPO is to its hyperparameters, and this reduction comes at a significant computational cost. On per-environment tuned performance, SMAC3 with Hyperband falls short of the best of 64 random PPO configurations, suggesting that for this pairing the reduction in sensitivity may not justify the substantial compute and engineering overhead AutoRL imposes.
\end{abstract}

\section{Introduction}
\label{sec:introduction}
AutoRL promises to solve reinforcement learning’s hyperparameter problem, but it may only shift it.
Modern reinforcement learning algorithms have dozens of hyperparameters whose interaction can swing learning curves between divergent and state-of-the-art \citep{henderson2018deep_rl_matters,engstrom2020implementation_matters,eimer2023hp_rl_tune,patterson2024cross_env_hpset_benchmark,adkins2024hyperparam_sensitivity_rl}, and tuning them by hand on every new environment is one of the dominant practical costs of deploying reinforcement learning to a new problem. AutoRL was proposed in response: rather than tune the reinforcement learning algorithm by hand, one nests it inside a black-box optimizer that allocates compute to candidate hyperparameter configurations and returns a high-performing one \citep{parkerholder2022autorl_survey,eimer2023hp_rl_tune}. But the optimizer is itself an algorithm with hyper-hyperparameters governing its exploration, surrogate model, and fidelity schedule. Do those choices matter as much as the reinforcement learning hyperparameters they replaced? Has AutoRL eliminated the tuning burden, or merely relocated it one level up the optimization stack? Whether AutoRL is a real solution or merely a relabeling therefore depends on a question that has not been measured: how sensitive is AutoRL to its own hyperparameters?

 Within reinforcement learning, recent work has formalized hyperparameter sensitivity as the gap between per-environment and cross-environment performance \citep{adkins2024hyperparam_sensitivity_rl} and benchmarked the cross-environment robustness of hyperparameter configurations \citep{patterson2024cross_env_hpset_benchmark}. Within the algorithm configuration and Bayesian optimization literature, work has highlighted that default optimizer settings are not neutral, that surrogate-model and budget choices materially affect the hyperparameters that are returned, and that fair comparisons between tuners must account for the tuner's own hyperparameters (hyper-hyperparameters) \citep{eggensperger2019pitfalls_algorithm_configuration,lindauer2019bo_hyperparams_impact}. The AutoRL literature, however, has so far evaluated AutoRL methods with their default hyperparameters and treated the optimizer as a fixed wrapper around the reinforcement learning inner loop \citep{parkerholder2022autorl_survey,eimer2023hp_rl_tune}, leaving open whether the same tuner produces stable recommendations under perturbations of its own hyperparameters across reinforcement learning environments. The hyper-hyperparameter sensitivity of AutoRL is therefore both definable from existing tools and empirically unknown.

In this paper, we apply the reinforcement learning hyperparameter sensitivity definition \citep{adkins2024hyperparam_sensitivity_rl} to the AutoRL setting and use it to test whether SMAC3+Hyperband, the standard multi-fidelity configuration of a widely used AutoML optimizer, resolves the hyperparameter problem for PPO.
The sensitivity of an AutoRL algorithm is the gap between per-environment and cross-environment performance over its own hyper-hyperparameters. Under this reframing, a successful AutoRL method is not one that beats untuned baselines on a benchmark suite, but one whose hyper-hyperparameter sensitivity is meaningfully lower than the hyperparameter sensitivity of the reinforcement learning algorithm it wraps, meaning that a practitioner need not worry about tuning the tuner.

We investigate this with the first empirical study of an AutoRL algorithm's hyper-hyperparameter sensitivity, totaling roughly 1.5 million PPO training runs in compute. Using the ARLBench library \citep{becktepe2026arlbench}, we tune PPO with SMAC3+Hyperband across twelve environment–budget configurations from Brax MuJoCo and classic control, sweeping 64 settings of a seven-dimensional hyper-hyperparameter space with 20 outer-loop replicates per setting at a per-tuner budget of 96 full PPO training runs.
By the criterion proposed above, SMAC3+Hyperband clears the bar. Across the twelve environment–budget configurations, its hyper-hyperparameter sensitivity is roughly 60\% lower than PPO's hyperparameter sensitivity. Two caveats temper this result. Per-environment tuned performance drops by about 10\% relative to PPO tuned per-environment with random search. And the sensitivity reduction is purchased at 96 times the compute of a single PPO training run. In this study, AutoRL meaningfully reduces sensitivity by moving the hyperparameter problem one level up the optimization stack, but it does so at a heavy compute cost.

\section{Layers of Hyperparameters}
\label{sec:hyper_problem}

Every AutoRL algorithm is built on a black-box optimizer whose behavior is governed by a vector of user-set parameters known as \emph{hyper-hyperparameters}. The specific hyper-hyperparameters depend on which optimizer is wrapped around the inner-loop reinforcement learning algorithm. Different AutoRL families expose different meta-level choices, e.g., racing thresholds in irace \citep{lopezibanez2016irace} and learning-curve extrapolation cutoffs in freeze-thaw schemes \citep{domhan2015learning_curve_extrapolation,swersky2014freeze_thaw}. Throughout this paper we instantiate AutoRL as SMAC3+Hyperband \citep{lindauer2022smac3,li2018hyperband}, which inherits hyper-hyperparameters from both of its components.

SMAC \citep{hutter2011smac,lindauer2022smac3} runs Bayesian optimization with a random-forest surrogate over evaluated (reinforcement learning hyperparameter, performance) pairs and selects new candidates by maximizing an expected-improvement acquisition function \citep{jones1998ego}. Several hyper-hyperparameters control this process. The maximum tree depth (\texttt{max\_depth}) limits how finely the random-forest surrogate partitions the hyperparameter space. The feature-subsampling ratio (\texttt{ratio\_features}) sets how many of the input dimensions are considered at each split. The minimum samples per split (\texttt{min\_samples\_split}) determines when a node stops being subdivided. The acquisition function's exploration parameter $\xi$ controls how aggressively new candidates are pulled away from current incumbents toward unexplored regions of the hyperparameter space. \footnote{We use the SMAC3 implementation; see \url{https://automl.github.io/SMAC3/latest/api/smac/acquisition/function/expected_improvement/}.}

Hyperband \citep{li2018hyperband} layers a multi-fidelity racing schedule on top of SMAC's candidate generator. Three hyper-hyperparameters shape the schedule. The reduction factor $\eta$ controls how aggressively candidates are eliminated at each successive halving rung, with a $1/\eta$ fraction promoted from each rung to the next. The minimum fidelity percentage $d_{\min}$ sets the smallest rung's budget as $d_{\min} \cdot B(e)$, where $B(e)$ is the per-environment maximum budget defined in Section~\ref{sec:envs}. The number of inner-loop seeds (\texttt{num\_seeds}) controls how many independent reinforcement learning training runs are averaged when scoring each candidate, trading per-candidate variance against the total number of candidates that fit in a fixed compute budget.

These hyper-hyperparameters are not innocuous defaults. Outside of reinforcement learning, work in algorithm configuration and Bayesian optimization has shown that meta-level choices change which configurations a tuner returns and how reliably it returns them: surrogate-model and acquisition-function choices change Bayesian-optimization outcomes \citep{lindauer2019bo_hyperparams_impact}, and the racing and budget policies of algorithm configurators change which configurations survive intensification \citep{eggensperger2019pitfalls_algorithm_configuration}. Within reinforcement learning, the seeds-per-evaluation hyper-hyperparameter has been observed to shift the configurations AutoRL recommends~\citep{eimer2023hp_rl_tune}.

Reinforcement learning hyperparameters that perform well in
one environment frequently fail to transfer to another \citep{patterson2024cross_env_hpset_benchmark}. The presumption that AutoRL inherits this same fragility, while empirically untested at the hyper-hyperparameter level, motivates our work.

\section{Hyperparameter sensitivity}
\label{sec:sensitivity}

Our goal is to measure the sensitivity of an algorithm to its hyperparameters across a set of environments. Let $H$ denote the algorithm's hyperparameter space, $\mathcal{E}$ a set of environments, and $J(e, x, \tau)$ the raw performance of the algorithm run on environment $e \in \mathcal{E}$ with hyperparameters $x \in H$ under seed $\tau$. The expected raw performance over seed randomness is
\begin{equation} \label{eq:jhat}
\hat{J}(e, x) \;=\; \mathbb{E}_\tau\!\left[J(e, x, \tau)\right].
\end{equation}
We normalize $\hat{J}$ to a $[0, 1]$ scale using $p_{\min}(e)$, the expected return of a uniform random policy on environment $e$, and $p_{\max}(e)$, the highest mean return observed across all hyperparameter configurations evaluated on environment $e$:
\begin{equation} \label{eq:gamma}
\Gamma(e, x) \;=\; \frac{\hat{J}(e, x) - p_{\min}(e)}{p_{\max}(e) - p_{\min}(e)}.
\end{equation}
Following \citet{adkins2024hyperparam_sensitivity_rl}, we define the sensitivity of the algorithm over $\mathcal{E}$ as the difference in normalized performance between the per-environment best and cross-environment best hyperparameter configurations:
\begin{equation} \label{eq:sensitivity}
     \Phi \;\doteq\; \underbrace{\frac{1}{|\mathcal{E}|} \sum_{e \in \mathcal{E}} \max_{x \in H} \Gamma(e, x)}_{\text{per-environment best}}
     \;-\;
     \underbrace{\max_{x \in H} \frac{1}{|\mathcal{E}|} \sum_{e \in \mathcal{E}} \Gamma(e, x)}_{\text{best single configuration across $\mathcal{E}$}}.
\end{equation}
The first term is what the algorithm achieves when its hyperparameters are tuned to each environment separately; the second is what it achieves when the single best hyperparameter configuration is used across all of $\mathcal{E}$. Their difference is non-negative as a consequence of Jensen's inequality and is the performance gained from per-environment tuning. A small $\Phi$ means there exists a single hyperparameter setting whose mean cross-environment performance is close to the per-environment optimum, so the algorithm is hyperparameter-robust over $\mathcal{E}$. A large $\Phi$ means tuning per environment is important to performance, and so the algorithm is hyperparameter-sensitive over $\mathcal{E}$.

We compute and compare $\Phi$ for two algorithms operating at adjacent levels of the optimization stack: an inner-loop base reinforcement learning algorithm, PPO, with hyperparameters $\theta \in H^{\mathrm{PPO}}$, and an outer-loop AutoRL method that wraps it, SMAC3+Hyperband (SMAC for short), with hyper-hyperparameters $h \in H^{\mathrm{SMAC}}$. We write their sensitivities as $\Phi_{\mathrm{PPO}}$ and $\Phi_{\mathrm{SMAC}}$, and use $J$, $\hat{J}$ and $\Gamma$ at both levels, with the argument $\theta$ or $h$ indicating which. The two cases differ in what $J$ measures.

For the inner-loop case with hyperparameter space $H^{\mathrm{PPO}}$ (Appendix~\ref{ap:rl_search_space}), $J(e, \theta, \tau)$ is the return obtained by training PPO on environment $e$ with hyperparameters $\theta$ under training seed $\tau$. The expectation in $\hat{J}$ averages over seeds.

For the AutoRL case (SMAC applied to PPO) with hyper-hyperparameter space $H^{\mathrm{SMAC}}$ (Table~\ref{tab:hyper_hyperparameter_space}), an AutoRL search trains PPO many times under different reinforcement learning hyperparameter configurations drawn from $H^{\mathrm{PPO}}$, scores each by its return on environment $e$, and returns the highest-scoring configuration, which we call the \emph{incumbent} $\theta^\star(e, h, s)$. The hyper-hyperparameters $h$ govern how the search proposes candidates, allocates budget, and fits its surrogate model. The outer-loop seed $s$ controls all randomness internal to the search, including the candidate-proposal order, the surrogate bootstrapping, and the seeds passed to PPO during evaluation. The performance of $h$ is the test return of its incumbent, $J(e, h, (s, \tau)) = J(e, \theta^\star(e, h, s), \tau)$, obtained by training PPO under the incumbent and evaluating on a test seed $\tau$ disjoint from any seed used during the search. There is randomness from both the outer-loop seed $s$ and the test seed $\tau$, so the seed in \eqref{eq:jhat} is the pair $(s, \tau)$ and the expectation in $\hat{J}$ averages over both.

\section{Experimental Setup}
\label{sec:setup}

We evaluate the hyper-hyperparameter sensitivity of a popular AutoRL optimizer, SMAC, and contrast it with the hyperparameter sensitivity of the underlying reinforcement learning algorithm, PPO. For each environment $e$ we run two parallel sweeps: (i) a random sweep over the reinforcement learning hyperparameter space $H^{\mathrm{PPO}}$ (described in Appendix~\ref{ap:rl_search_space}), which yields an estimate of $\Phi_{\mathrm{PPO}}$ from \eqref{eq:sensitivity}, and (ii) a random sweep over the hyper-hyperparameter space $H^{\mathrm{SMAC}}$ (noted in Table~\ref{tab:hyper_hyperparameter_space} and further described in Appendix~\ref{ap:hyper_hyper_space}) of SMAC3+Hyperband applied to PPO on $e$, which yields $\Phi_{\mathrm{SMAC}}$.

\begin{table}[ht]
\small
\centering
\caption{The seven hyper-hyperparameters of SMAC3+Hyperband that define $H^{\mathrm{SMAC}}$ for our experiments.}
\label{tab:hyper_hyperparameter_space}
\begin{tabular}{lll}
\toprule
Hyper-hyperparameter            & Type    & Values                            \\
\midrule
\multicolumn{3}{l}{\bf{Hyperband:}} \\
\texttt{num\_seeds}             & Ordinal & $\{1, 3, 5, 7, 9\}$               \\
$d_{\min}$                      & Ordinal & $\{1\%, 2\%, 5\%, 10\%, 20\%\}$   \\
$\eta$                          & Integer & $[2, 6]$                          \\
\midrule
\multicolumn{3}{l}{\bf{SMAC random-forest surrogate}:} \\
\texttt{max\_depth}             & Ordinal & $\{5, 10, 15, 20, 30\}$           \\
\texttt{ratio\_features}        & Ordinal & $\{1/6, 2/6, 3/6, 4/6, 5/6\}$     \\
\texttt{min\_samples\_split}    & Integer & $[1, 5]$                          \\
\midrule
\multicolumn{3}{l}{\bf{SMAC acquisition function}:} \\
$\xi$                           & Float   & $[0, 0.1]$                        \\
\bottomrule
\end{tabular}
\end{table}

For implementation, we took a recent (and actively updated) AutoRL library ARLBench~\citep{becktepe2026arlbench} and simply wrapped it in an outer random hyper-hyperparameter search. This was done to ensure that our conclusions are based on a library that is widely used by the AutoRL community and to ensure all optimizations and implementation choices align with the SOTA in AutoRL.\footnote{Our code will be available at \url{https://github.com/jadkins99/hyper-hyperparameters}.}

\subsection{Environments and compute budget}
\label{sec:envs}

We use eight environments drawn from two families. The classic-control suite \citep{sutton1998introduction,brockman2016openai_gym} consists of Acrobot, CartPole, MountainCar, and Pendulum, run through gymnax~\citep{lange2022gymnax}; the Brax suite \citep{freeman2021brax} consists of Ant, HalfCheetah, Hopper, and Humanoid. We intentionally selected two different classes: small-scale classic-control tasks that are surprisingly challenging for popular reinforcement learning agents \citep{patterson2024empirical_design_rl}, and MuJoCo tasks that remain the first choice in benchmarking continuous-control agents. We evaluate the Brax environments at both 3M (standard) and 50M (the longer horizon used by \citet{becktepe2026arlbench}) learning horizons, giving twelve total $(\text{environment}, \text{horizon})$ settings. PPO is run on all twelve settings.

We fix a per-setting training budget that bounds the cost of a single reinforcement learning training run. Let $B(e)$ denote the maximum number of environment interaction steps used to train one PPO instance in environment $e$:
\[
B(e) =
\begin{cases}
5 \times 10^{7}, & \text{if } e \text{ is a Brax environment at the 50M horizon}, \\
3 \times 10^{6}, & \text{if } e \text{ is a Brax environment at the 3M horizon}, \\
5 \times 10^{5}, & \text{if } e \text{ is a classic-control environment}.
\end{cases}
\]
Each hyperparameter-environment-seed combination of PPO is run for $B(e)$ steps, whereas each hyper-hyperparameter-environment-seed combination of SMAC is run for $96\,B(e)$ steps. The process of tuning
the tuner uses almost 100 times more compute than tuning PPO.\footnote{Our per-tuner budget of 96 full PPO training runs is larger than the small (16) and large (64) budgets evaluated by \citet{eimer2023hp_rl_tune} on Brax tasks.}

\subsection{Bilevel evaluation protocol}
\label{sec:protocol}

The sensitivity of PPO was computed in a similar way to previous work \citep{adkins2024hyperparam_sensitivity_rl}. We sample $64$ hyperparameter configurations from $H^{\mathrm{PPO}}$ (Appendix~\ref{ap:rl_search_space}) with a fixed sampling seed and evaluate the same configurations in all twelve settings, as the cross-environment term of \eqref{eq:sensitivity} requires. Each configuration is trained for $B(e)$ steps under $20$ seeds mirroring the design of the AutoRL sweep described below.

\begin{figure}[t]
  \centering
  \includegraphics[width=1.0\linewidth]{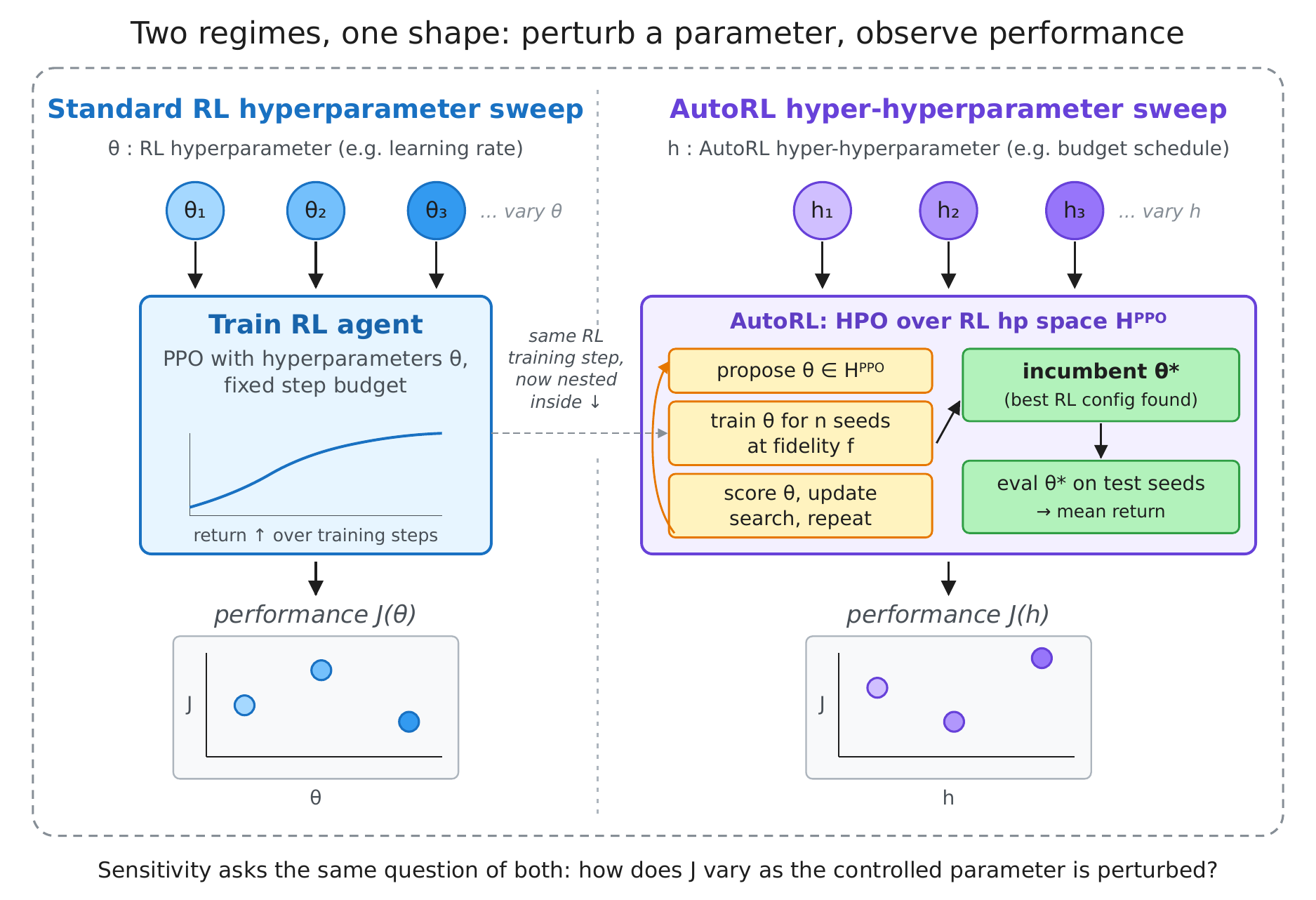}
  \caption{Bilevel AutoRL protocol: hyper-hyperparameters configure the outer SMAC3+Hyperband loop, which proposes reinforcement learning hyperparameters to the inner training loop, and the resulting incumbent is scored on held-out test seeds.}
  \label{fig:bilevel_autorl}
\end{figure}

Computing hyper-hyperparameter sensitivity requires careful consideration of the bilevel optimization that occurs with AutoRL experiments. The outer loop is SMAC3 \citep{lindauer2022smac3,hutter2011smac} with multi-fidelity intensification provided by Hyperband \citep{li2018hyperband,jamieson2016successive_halving}. A hyper-hyperparameter setting $h \in H^{\mathrm{SMAC}}$ configures this outer loop, which proposes reinforcement learning hyperparameter configurations $\theta \in H^{\mathrm{PPO}}$ and assigns each a fidelity, the number of steps PPO runs in environment $e$ with configuration $\theta$ in order to estimate its performance. Hyperband manages the fidelity schedule to use fewer environment interactions per hyperparameter combination. It proposes a sequence of rungs whose budgets grow geometrically with reduction factor $\eta$ between $B_{\min}(e) = d_{\min} \cdot B(e)$ and $B(e)$, and promotes a $1/\eta$ fraction of candidates from each rung to the next. Each proposal is evaluated by training PPO at its assigned fidelity, averaged over $n$ inner-loop seeds (\texttt{num\_seeds}), and the resulting performance is returned to SMAC, which fits a random-forest surrogate over evaluated $(\theta, \text{performance})$ pairs and selects new candidates by maximizing an expected-improvement acquisition function~\citep{jones1998ego} with exploration parameter $\xi$. When the outer-loop budget is exhausted, the AutoRL run returns the incumbent, the configuration with the best observed tuning-time performance, $\theta^{\star}(e, h, s)$, where $s$ indexes the SMAC seed (i.e.~the realization of the outer loop's randomness). The incumbent is then retrained from scratch on a fixed set of held-out test seeds at full fidelity to produce the score that enters the sensitivity estimate.

Each AutoRL run has a fixed budget of $96\,B(e)$ steps that SMAC partitions across the reinforcement learning hyperparameter configurations it evaluates, and we charge the cost of the inner-loop seed count $n$ explicitly to this budget. If a candidate is evaluated at fidelity $f$ using $n$ seeds, the evaluation costs $n f$ environment steps, so a tuning run admits at most $96\,B(e) / (n f)$ such evaluations at fidelity $f$, and at full fidelity this collapses to $96 / n$ candidates. This budgeting differs from prior AutoRL work \citep{eimer2023hp_rl_tune}, where increasing the number of inner-loop seeds implicitly increased the total step count rather than reducing the number of distinct hyperparameter combinations evaluated. Table~\ref{tab:hyper_hyperparameter_space} summarizes the seven dimensions of the hyper-hyperparameter space $H^{\mathrm{SMAC}}$, with each dimension's type and range. Four control SMAC's surrogate and acquisition function; three control Hyperband's schedule. We sample $64$ hyper-hyperparameter configurations from $H^{\mathrm{SMAC}}$, and for each $(h, e)$ pair we run the outer loop $|\mathcal{S}| = 20$ times, each with a distinct SMAC seed, so that variability across SMAC's stochastic decisions (initial design, candidate generation, fidelity allocation, and tie-breaking inside Hyperband) is absorbed into the score distribution rather than confounded with the hyper-hyperparameter setting. Figure~\ref{fig:bilevel_autorl} summarizes the bilevel structure of our experiments.

\subsection{Final evaluation and metrics}
\label{sec:metrics}

Let $\theta^{\star}(e, h, s)$ denote the incumbent returned by SMAC under $(e, h, s)$, and let $J(e, \theta, \tau)$ denote the test-time return obtained by training PPO from scratch with hyperparameters $\theta$ on environment $e$ under test seed $\tau$ for $B(e)$ steps. We use ten held-out test seeds, $\tau_1, \dots, \tau_{10}$ disjoint from the seeds used during tuning. For the AutoRL sweep, the per-(SMAC-seed) test score is
\begin{equation}
\tilde{J}(e, h, s) \;\doteq\; \frac{1}{10} \sum_{i=1}^{10} J\!\left(e, \theta^{\star}(e, h, s), \tau_i\right),
\end{equation}
which we average over the $|\mathcal{S}| = 20$ SMAC seeds:
\begin{equation}
\hat{J}(e, h) \;\doteq\; \frac{1}{20} \sum_{s \in \mathcal{S}} \tilde{J}(e, h, s).
\end{equation}
For the random sweep over $H^{\mathrm{PPO}}$, the analogous score for a sampled hyperparameter $\theta$ averages over its $20$ seeds $\tau'_1, \dots, \tau'_{20}$:
\begin{equation}
\hat{J}(e, \theta) \;\doteq\; \frac{1}{20} \sum_{i=1}^{20} J\!\left(e, \theta, \tau'_i\right).
\end{equation}

Performance is normalized per environment to $[0, 1]$ using \eqref{eq:gamma}, with $p_{\min}(e)$ taken to be the mean return of a uniformly-random policy on environment $e$ averaged over $20$ evaluation seeds, and $p_{\max}(e)$ taken to be the largest $\hat{J}$ achieved on environment $e$.

Following \citet{adkins2024hyperparam_sensitivity_rl}, we summarize each algorithm as a single point in a sensitivity plane. The horizontal axis is the sensitivity $\Phi$ from \eqref{eq:sensitivity}, and the vertical axis is the per-environment tuned performance, the first term of \eqref{eq:sensitivity}. Points further left are less sensitive, and points higher up perform better when tuned per environment. Because $\Phi$ is the per-environment tuned performance minus the performance of the best single configuration across $\mathcal{E}$, the vertical coordinate minus the horizontal coordinate is that cross-environment performance, and all points on a slope-one line share it. We draw this line through the PPO point. A SMAC point above the line means its best single hyper-hyperparameter setting outperforms PPO's best single hyperparameter setting across $\mathcal{E}$, so the reduction in sensitivity outweighs any loss in per-environment tuned performance; a point below the line means the opposite. Figures~\ref{fig:planes_all} and~\ref{fig:planes_subsets} in Section~\ref{sec:experiments} report both algorithms in this plane.

\section{Experiments}
\label{sec:experiments}
We now compare the sensitivity and performance of tuning PPO's hyperparameters with random search against tuning SMAC's hyper-hyperparameters with random search. This required running and aggregating over 1.5 million PPO runs across the RL and AutoRL experiments.

Such large sweeps of algorithm configurations inevitably will result in unstable hyperparameter combinations causing PPO to diverge, which must be accounted for in a fair way.
We consider two different methodological choices. The first is to replace the performance of divergent runs with the performance achieved by the random policy. This choice means divergent runs contribute $\Gamma = 0$ to the per-configuration mean, reducing the score of that configuration. Another choice is to follow the approach of \citet{adkins2024hyperparam_sensitivity_rl}, which omits any configuration whose divergence rate exceeds 10\% of seeds in any environment, removing it from the sensitivity calculation entirely. We report results under both.

\begin{figure}[t]
    \centering
    \includegraphics[width=\linewidth]{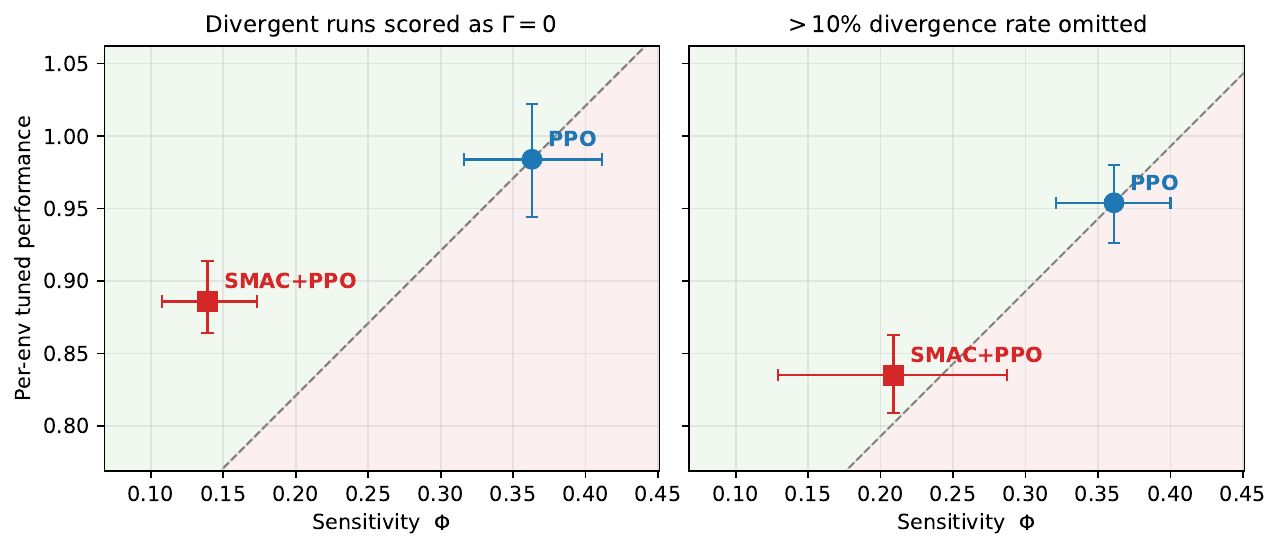}
    \caption{Sensitivity plane on the full twelve-environment set under both methodologies, following \citet{adkins2024hyperparam_sensitivity_rl}. The $x$-axis is sensitivity $\Phi$; the $y$-axis is per-environment tuned performance. The dashed line is the slope-1 diagonal through the PPO reference point: above the line corresponds to a net advantage for SMAC (sensitivity reduction exceeds performance loss); below corresponds to a net disadvantage. Error bars are 95\% bootstrap CIs over $1000$ resamples.}
    \label{fig:planes_all}
\end{figure}

\begin{figure}[t]
    \centering
    \includegraphics[width=\linewidth]{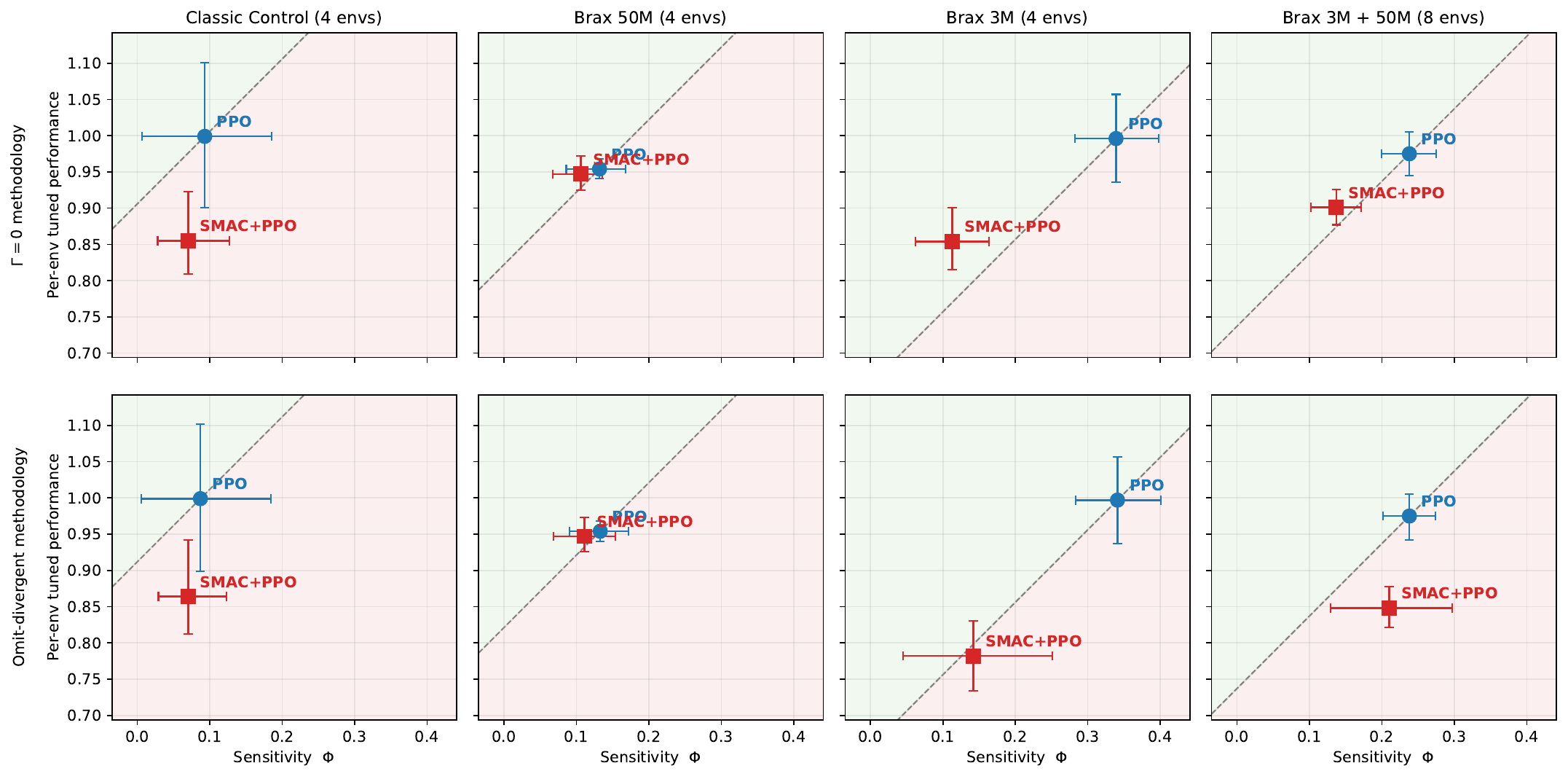}
    \caption{Sensitivity plane broken down by environment subset under both methodologies. Top row scores divergent runs as $\Gamma = 0$; bottom row omits hyperparameters with $>10\%$ divergence rate. Axes and error bars as in Figure~\ref{fig:planes_all}.}
    \label{fig:planes_subsets}
\end{figure}

Figure~\ref{fig:planes_all} shows that SMAC meaningfully reduces sensitivity relative to PPO's hyperparameter sensitivity, but at the cost of lower per-environment tuned performance. Even with per-environment tuned hyper-hyperparameters, SMAC’s incumbents perform worse than PPO with per-environment tuned hyperparameters. This agrees in direction with \citet{becktepe2026arlbench}, who find no clear separation between SMAC and random search when tuning PPO at equal budgets.
Figure~\ref{fig:planes_subsets} reveals the reduction in sensitivity is driven entirely by the Brax environments; on classic control SMAC appears just as sensitive as PPO.  Whether the Brax reduction is a net benefit depends on which methodology one accepts. Under $\Gamma = 0$, SMAC shows sensitivity reduction greater than peak performance loss on every Brax subset and on the full twelve-environment set. Under the omit-divergent filter, its sensitivity reduction is smaller than its loss in peak performance on the Brax subsets, but not on the full twelve-environment set. Exact per-subset values appear in Appendix~\ref{ap:sensitivity_tables}.

We advocate for the $\Gamma = 0$ approach over the omit-divergent filter for two reasons. First, divergent training is a real failure mode of a hyperparameter setting. In a deployment of an AutoRL pipeline, divergence on more than 10\% of seeds in some environment is genuinely failing, and an evaluation that excludes those failures hides them rather than penalizing them. Setting $\Gamma = 0$ for divergent runs reflects the failure in the hyperparameter's mean score.

Second, the filtering approach could leave different numbers of configurations per algorithm, introducing maximization bias.  When applied to our evaluation of PPO hyperparameters and SMAC hyper-hyperparameters, 25 of 64 hyperparameter combinations and 41 hyper-hyperparameter combinations are removed. As a consequence the per-environment best and cross-environment best terms in equation \ref{eq:sensitivity} are both maxima over the smaller surviving pool, and the expected maximum increases with pool size as a consequence of maximization bias. The filter therefore introduces a maximization bias toward whichever algorithm has more configs surviving. In our results the bias goes against AutoRL. We therefore recommend modifying the methodology of \citet{adkins2024hyperparam_sensitivity_rl} to (i) score divergent runs as $\Gamma = 0$ rather than omitting them, and (ii) set $p_{\min}$ as the per-environment random-policy baseline rather than the bottom 5th percentile of filtered performance. Under this scoring, the per-environment and cross-environment best terms in equation \ref{eq:sensitivity}  are maxima over equally sized pools, so pool size favors neither algorithm. The  compute however is not matched as was discussed in Section \ref{sec:envs}.

\subsection{Which hyper-hyperparameters drive divergent incumbents?}
\label{sec:divergence}

The observation of divergent runs raises the question of which hyper-hyperparameters cause SMAC to produce divergent incumbents. For each of the seven hyper-hyperparameters in our space, we computed the Spearman correlation between its value and the per-configuration divergence rate (Table~\ref{tab:num_seeds_correlation}). Only $\texttt{num\_seeds}$, the number of inner-loop seeds SMAC averages over per candidate, is significantly correlated with divergence. When $\texttt{num\_seeds} = 1$, SMAC evaluates each candidate hyperparameter combination with a single PPO run, and its random-forest surrogate is fit to these single-seed estimates. A combination with somewhat aggressive settings (e.g., a high learning rate) can occasionally produce a strong score on a lucky seed even when the same combination would diverge under most other seeds. SMAC's surrogate then promotes the combination to incumbent based on that lucky run, and when the incumbent is retrained on the test seeds it then diverges.
 Many AutoRL papers still use $\texttt{num\_seeds} = 3$ \citep{eimer2023hp_rl_tune, becktepe2026arlbench}.  Given the high level of noise in reinforcement learning experiments, the surrogate will likely benefit from additional inner-loop seeds per candidate to learn a reliable mapping from hyperparameters to expected return.

\begin{table}[ht]
\centering
\caption{Spearman correlations between each of the seven hyper-hyperparameters and the per-configuration divergence rate. Only $\texttt{num\_seeds}$ is statistically significant.}
\label{tab:num_seeds_correlation}
\begin{tabular}{lcc}
\toprule
Hyper-hyperparameter            & Spearman $\rho$ & $p$-value      \\
\midrule
$\texttt{num\_seeds}$           & $-0.64$         & $< 10^{-4}$    \\
$\eta$                          & $+0.14$         & $0.29$         \\
$\texttt{min\_samples\_split}$  & $+0.14$         & $0.29$         \\
$d_{\min}$                      & $-0.10$         & $0.45$         \\
$\xi$                           & $+0.08$         & $0.55$         \\
$\texttt{max\_depth}$           & $-0.03$         & $0.82$         \\
$\texttt{ratio\_features}$      & $-0.02$         & $0.87$         \\
\bottomrule
\end{tabular}
\end{table}

\subsection{Which hyper-hyperparameters drive the per-environment-tuning gap?}
\label{sec:fanova}

Sensitivity $\Phi_{\mathrm{SMAC}}$ measures the aggregate cost of cross-environment tuning, but does not say which hyper-hyperparameters are responsible. We use  fANOVA \citep{hutter2014fanova} to decompose the variance of SMAC's performance surface and isolate per-dimension contributions. We input environment as a categorical feature to the fANOVA so that the per-environment-tuning signal appears as an explicit interaction term.

 fANOVA \citep{hutter2014fanova} fits a random forest surrogate model to a performance surface and decomposes its total variance into orthogonal pieces, one per subset of the input dimensions, with each piece's importance summing to one across subsets. We fit the surrogate on $\Gamma(e, h)$ values across our twelve environments and 64 hyper-hyperparameter configurations. We treat environment as a categorical input alongside the seven hyper-hyperparameters. Writing $h = (h_1, \dots, h_7)$, for each hyper-hyperparameter $h_k$ we report two variance components: (1) $V_k$ attributable to $h_k$ alone after averaging over environment and the other six hyper-hyperparameters, and (2) $V_{k, E}$ attributable to $h_k$ and environment varying jointly beyond either alone.  A hyper-hyperparameter with $V_k \gg V_{k, E}$ matters globally but does not need per-environment tuning. A hyper-hyperparameter with $V_{k, E}$ comparable to or larger than $V_k$ has an environment-conditional effect and is part of what drives sensitivity, requiring per-environment tuning of hyper-hyperparameter $h_k$.

\begin{figure}[htbp]
  \begin{minipage}{0.65\textwidth}
    \centering
    \includegraphics[width=\textwidth]{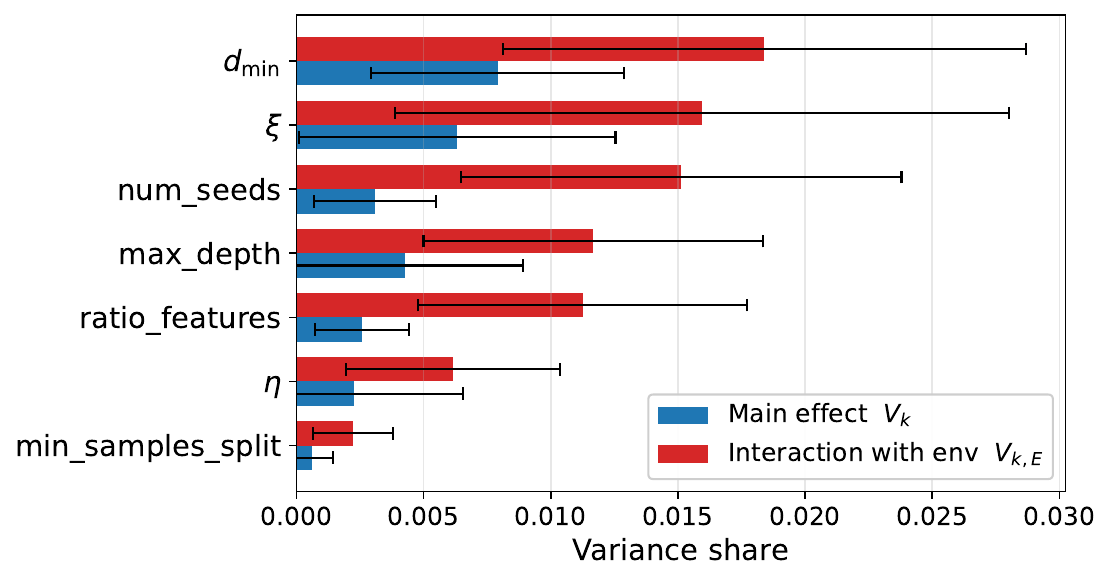}
  \end{minipage}
  \hfill
  \begin{minipage}{0.35\textwidth}
    \caption{ fANOVA importances over the twelve-environment dataset. Blue bars are $V_k$, the variance share attributable to each hyper-hyperparameter on average across environments. Red bars are $V_{k, E}$, the additional share from each hyper-hyperparameter's effect varying across environments. Error bars are bootstrap standard deviations across the 64 trees of the random forest. Sorted by $V_{k, E}$.
    }
    \label{fig:fanova}
  \end{minipage}
\end{figure}

In Figure~\ref{fig:fanova}, we see $V_{k, E}$ exceeds $V_k$ for every hyper-hyperparameter, meaning each must be tuned per environment and one configuration does not work across environments. The ranking by $V_{k, E}$ places $d_{\min}$ first, $\xi$ second, and $\texttt{num\_seeds}$ third, spreading the per-environment-tuning gap across all seven dimensions rather than concentrating it on a single axis. When applying SMAC in a new simulator, practitioners should focus tuning effort on the hyper-hyperparameters with the highest $V_{k, E}$, as these are the dimensions whose influence on $\Gamma$ is most environment-dependent. On the other hand, hyper-hyperparameters with small $V_{k, E}$ can be set once and reused. Figure~\ref{fig:fanova} displays only 14 of the $2^8 = 256$ subsets in the decomposition; a table describing the rest of the variance decomposition over all 256 subsets is reported in Appendix~\ref{ap:fanova_budget}.

\section{Discussion, limitations, and future work}
\label{sec:discussion}

SMAC's reduction in sensitivity, even setting the methodology question aside, comes with a structural assumption that limits its scope. The method as typically used and implemented in popular libraries requires repeatedly retraining the underlying reinforcement learning algorithm under different hyperparameter settings on the same environment, which presupposes a simulator that can be reset to an initial state and run many times over. For real-world deployments, continual learning settings, or any task where the agent only interacts with the environment once, this asynchronous AutoRL framework as currently posed does not apply. The hyperparameter problem in those settings is a meta-learning, online-adaptation, or fully-specified-algorithm problem, not a tuning problem. In addition, hyperparameter optimization can, in principle, be done in an online streaming fashion~\citep{hakhverdyan2024accounting}, though there has been scant work in this direction.

Another implicit assumption of AutoRL is that a black-box optimization  algorithm can more effectively tune the hyperparameters of a reinforcement learning algorithm than more naive approaches.
There appears to be little evidence in the literature to support this claim---in fact, \citet{becktepe2026arlbench} report random search is often at least as effective. Our results provide counterevidence for SMAC tuning PPO. Averaged over the environment set, the best of 64 random PPO configurations (each run with 20 seeds) outperformed the incumbents of SMAC runs with a budget of 96 full PPO  runs, even when SMAC’s hyper-hyperparameters were tuned per environment. Finding those per-environment hyper-hyperparameters cost roughly a hundred times the compute of the entire random sweep.
Rather than building better tuners, another direction is to design reinforcement learning algorithms with fewer hyperparameters, or at least reinforcement learning algorithms where the hyperparameter-performance surface is not that difficult to optimize.

There are several limitations of our setup and experiment that should be noted. We evaluate a single AutoRL algorithm (SMAC3+Hyperband) and a single inner-loop algorithm (PPO). We sample 64 hyper-hyperparameter configurations in seven dimensions, and a more substantive sampling of the space could show more sensitivity than we report. The seven hyper-hyperparameters we sweep span three components of SMAC3+Hyperband (the multi-fidelity schedule, the surrogate model, and the acquisition function), but they are not the only candidates. Other hyper-hyperparameters could plausibly affect SMAC's sensitivity, including the size and sampling strategy of its initial design, the number of trees in the random-forest surrogate, and the local-search settings used to optimize the acquisition function. Finally, our environment set spans four Brax MuJoCo locomotion tasks (at two training horizons each) and four classic-control tasks. Six of the eight environments have dense rewards (except for Acrobot and MountainCar), and all are fully observable. Results on a more diverse environment set could change our conclusions in either direction.

Although more environments, reinforcement learning algorithms, and hyper-hyperparameters would be ideal, the scale of our experiment was already substantial. The experiment was over 1.5 million PPO runs across 12 environments, 64 hyper-hyperparameter configurations, and 20 outer-loop SMAC seeds. Each AutoRL experiment consumed 96 times the compute of a single PPO training run and in Brax we also trained for 50 million steps---common practice is 3M---to replicate the setting used in prior AutoRL experiments~\citep{becktepe2026arlbench}. The experiments reported in this paper consumed just under 10 GPU-years, or about 12 times the cost of running on 57 games of Atari with five seeds per game. Increasing the size of this experiment would require substantial increases in runtime and compute resources. Given the computational expense involved, and given that our results do not suggest a clear advantage for SMAC, exploring online optimization, meta-learning methods, or developing reinforcement learning algorithms with fewer hyperparameters seems like a prudent direction for future study.

\begin{ack}
This research was supported by grants from the Alberta Machine Intelligence Institute (Amii), Canada CIFAR AI Chairs, and NSERC. Compute was made available by the Digital Research Alliance of Canada.
\end{ack}

\bibliography{main}
\bibliographystyle{plainnat}

\appendix

\newpage
\section{Appendix}

\subsection{Appendix: SMAC+Hyperband Overview}

Classical hyperparameter optimization treats training and evaluation as a black-box function and searches over a user-specified space under a finite evaluation budget.  Grid search and random search provide simple baselines, but they scale poorly as dimensionality grows and as each evaluation becomes expensive, as in reinforcement learning.

Bayesian optimization (BO) improves sample efficiency by fitting a probabilistic surrogate model to past evaluations and selecting new candidates by optimizing an acquisition function \citep{jones1998ego,snoek2012practical_bo}.

SMAC extends BO to the mixed, conditional, and categorical spaces common in algorithm configuration by replacing Gaussian processes with random forests and by coupling modeling to an aggressive racing procedure \citep{hutter2011smac,breiman2001random_forests}.  The random-forest surrogate supports heterogeneous hyperparameters and conditional structure, and the intensification mechanism allocates evaluations toward promising configurations to handle noise and reduce wasted compute \citep{hutter2011smac}.

Multi-fidelity optimization reduces the cost of expensive evaluations by allocating small budgets to many candidates and increasing budget only for the most promising.  Successive Halving formalizes this idea as iterative selection under increasing resource levels, and Hyperband extends it by sweeping a family of bracket schedules to trade breadth for depth \citep{jamieson2016successive_halving,li2018hyperband}.

BOHB combines model-based search with Hyperband-style resource allocation by using a probabilistic model to bias sampling toward promising regions while retaining multi-fidelity racing \citep{falkner2018bohb}.  This combination illustrates a recurring pattern in AutoML: modeling improves sample efficiency, while multi-fidelity mechanisms reduce per-sample cost, but the combined system inherits hyper-hyperparameters from both layers.
SMAC3+Hyperband is essentially BOHB's Hyperband-style multi-fidelity racing paired with SMAC's model-based BO core (random-forest surrogate + EI acquisition) instead of BOHB's TPE sampler.

\subsection{Appendix: Inner-loop reinforcement learning search spaces}
\label{ap:rl_search_space}

The PPO hyperparameter space $H^{\mathrm{PPO}}$ has identical ranges for the SMAC inner loop and the random-search baseline on both the Brax and classic-control suites.

\textbf{Shared hyperparameters.} Learning rate (log-uniform on $[10^{-6}, 10^{-1}]$), entropy coefficient (uniform on $[0, 0.5]$), GAE $\lambda$ (uniform on $[0.8, 0.9999]$), policy clip $\epsilon$ (uniform on $[0, 0.5]$), value-function clip $\epsilon$ (uniform on $[0, 0.5]$), value-function coefficient (uniform on $[0, 1]$, default $0.5$), max gradient norm (uniform on $[0, 1]$), and advantage-normalization flag (categorical $\{\text{True}, \text{False}\}$), minibatch size ($\{512, 1024, 2048\}$).

\subsection{Appendix: Hyper-hyperparameter Search Space}
\label{ap:hyper_hyper_space}

\textbf{Number of Seeds.}
The number of independent random seeds used to evaluate each configuration; randomly sampled from $\{1, 3, 5, 7, 9\}$.
This value determines how many runs are aggregated when computing the performance estimate of a configuration.

\vspace{0.75em}

\textbf{Minimum Fidelity Percentage.}
The fraction of the maximum budget allocated to the smallest rung; randomly sampled from $\{1\%, 2\%, 5\%, 10\%, 20\%\}$.
This value sets the smallest training budget assigned to any configuration during the first stage of multi-fidelity evaluation.

\vspace{0.75em}

\textbf{Successive Halving Reduction Factor.}
The reduction factor controlling how many configurations survive each successive halving round; randomly sampled from the integers $[2, 6]$.
At each rung, approximately a $1/\eta$ fraction of configurations are promoted to the next budget level.

\vspace{0.75em}

\textbf{Random Forest Maximum Depth.}
The maximum depth allowed for each tree in the surrogate random forest model; randomly sampled from $\{5, 10, 15, 20, 30\}$.
This parameter limits the depth of decision trees used to model the relationship between hyperparameters and performance.

\vspace{0.75em}

\textbf{Feature Subsampling Ratio.}
The fraction of features considered at each split in the random forest; randomly sampled from $\{1/6, 2/6, 3/6, 4/6, 5/6\}$.
This value determines the proportion of available hyperparameter dimensions evaluated when constructing each tree split.

\vspace{0.75em}

\textbf{Minimum Samples per Split.}
The minimum number of samples required to split a node in a tree; randomly sampled from the integers $[1, 5]$.
This parameter constrains when further partitioning of training data is permitted during tree construction.

\vspace{0.75em}

\textbf{Acquisition Exploration Parameter.}
The exploration parameter in the acquisition function; randomly sampled from the continuous interval $[0.0, 0.1]$.
This value modifies the improvement threshold used when ranking candidate configurations during surrogate-based selection.

\subsection{Appendix: Sensitivity tables}
\label{ap:sensitivity_tables}

The following two tables tabulate the per-environment tuned performance, cross-environment performance, and sensitivity $\Phi$ for PPO under random search and SMAC+Hyperband, both reported under the $\Gamma = 0$ methodology. They correspond to the $\Gamma = 0$ panels of Figure~\ref{fig:planes_all} and Figure~\ref{fig:planes_subsets}.

\begin{table}[ht]
\centering
\caption{PPO sensitivity, per-environment tuned performance, and cross-environment performance under random search over $H^{\mathrm{PPO}}$. Divergent runs are scored as $\Gamma = 0$. Reported values are bootstrap medians with 95\% bootstrap percentile CIs over $1000$ resamples.}
\label{tab:ppo_metrics}
\begin{tabular}{lccc}
\toprule
Subset & Per-env tuned & Cross-env tuned & Sensitivity $\Phi$ \\
\midrule
Classic Control       & 0.999 [0.901, 1.101] & 0.907 [0.851, 0.956] & 0.093 [0.006, 0.185] \\
Brax 50M              & 0.954 [0.941, 0.968] & 0.823 [0.786, 0.868] & 0.132 [0.086, 0.168] \\
Brax 3M               & 0.996 [0.936, 1.057] & 0.657 [0.601, 0.710] & 0.339 [0.282, 0.398] \\
Brax (3M + 50M)       & 0.975 [0.945, 1.005] & 0.738 [0.702, 0.775] & 0.238 [0.200, 0.275] \\
All twelve environments       & 0.984 [0.944, 1.022] & 0.621 [0.587, 0.653] & 0.363 [0.316, 0.411] \\
\bottomrule
\end{tabular}
\end{table}

\begin{table}[ht]
\centering
\caption{SMAC+Hyperband sensitivity, per-environment tuned performance, and cross-environment performance under random search over $H^{\mathrm{SMAC}}$. Divergent runs are scored as $\Gamma = 0$. Reported values are bootstrap medians with 95\% bootstrap percentile CIs over $1000$ resamples.}
\label{tab:autorl_metrics}
\begin{tabular}{lccc}
\toprule
Subset & Per-env tuned & Cross-env tuned & Sensitivity $\Phi$ \\
\midrule
Classic Control       & 0.855 [0.809, 0.923] & 0.781 [0.734, 0.862] & 0.070 [0.028, 0.127] \\
Brax 50M              & 0.947 [0.925, 0.972] & 0.841 [0.814, 0.875] & 0.106 [0.067, 0.136] \\
Brax 3M               & 0.854 [0.815, 0.901] & 0.740 [0.705, 0.790] & 0.113 [0.062, 0.164] \\
Brax (3M + 50M)       & 0.901 [0.877, 0.926] & 0.763 [0.737, 0.796] & 0.137 [0.102, 0.171] \\
All twelve environments       & 0.886 [0.864, 0.914] & 0.747 [0.723, 0.775] & 0.139 [0.108, 0.173] \\
\bottomrule
\end{tabular}
\end{table}

\begin{table}[ht]
\centering
\caption{Mean return in each environment. Random policy is the mean return of a uniformly random policy. Per-env is the best configuration for that environment: PPO hyperparameters for PPO, hyper-hyperparameters for SMAC. Cross-env is the single configuration with the best mean normalized performance across all twelve environments, used in every row. Returns are computed as in Section~\ref{sec:metrics}, with divergent runs scored as the random policy ($\Gamma = 0$).}
\label{tab:per_env}
\begin{tabular}{lrrrrr}
\toprule
 & & \multicolumn{2}{c}{PPO} & \multicolumn{2}{c}{SMAC} \\
\cmidrule(lr){3-4} \cmidrule(lr){5-6}
Environment & Random policy & Per-env & Cross-env & Per-env & Cross-env \\
\midrule
Acrobot           & $-498.9$  & $-75.4$  & $-166.8$  & $-75.3$  & $-75.3$  \\
CartPole          & 21.8      & 500.0    & 353.6     & 485.6    & 472.0    \\
MountainCar       & $-200.0$  & $-137.0$ & $-200.0$  & $-178.5$ & $-188.1$ \\
Pendulum          & $-1242.2$ & $-821.9$ & $-1209.3$ & $-867.9$ & $-961.6$ \\
\midrule
Ant (3M)          & $-12.9$   & 1535.9   & 1535.9    & 1345.6   & 968.2    \\
HalfCheetah (3M)  & $-282.9$  & 2476.5   & 2476.5    & 1482.9   & 1482.9   \\
Hopper (3M)       & 19.2      & 2660.4   & 218.4     & 2766.8   & 2766.8   \\
Humanoid (3M)     & 122.4     & 4362.4   & 2458.8    & 3130.3   & 2373.4   \\
\midrule
Ant (50M)         & $-12.7$   & 5610.9   & 5610.9    & 4923.6   & 4923.6   \\
HalfCheetah (50M) & $-282.9$  & 7267.3   & 5710.3    & 9027.2   & 9014.1   \\
Hopper (50M)      & 19.2      & 3478.6   & 2345.9    & 2873.9   & 1601.2   \\
Humanoid (50M)    & 122.6     & 8674.0   & 8317.5    & 8405.0   & 7742.6   \\
\bottomrule
\end{tabular}
\end{table}

\newpage
\subsection{Appendix: Full fANOVA variance decomposition}
\label{ap:fanova_budget}

Figure~\ref{fig:fanova} displays only 14 of the $2^8 = 256$ subsets in the variance decomposition. Table~\ref{tab:fanova-budget} reports the full variance decomposition. The variance share of environment alone, $V_E = \mathbb{F}_{\{0\}}$, carries the bulk of total variance and is omitted from the bar chart because it reflects baseline performance differences across environments rather than any hyper-hyperparameter effect. The remainder splits between the seven $V_k$ and seven $V_{k, E}$ values plotted in Figure~\ref{fig:fanova}, plus 241 other subsets that include hyper-hyperparameter pairwise interactions and all three-and-higher-order interactions. Those 241 subsets together carry roughly $0.20$ of total variance, none of which is the per-environment-tuning signal we set out to measure.

\begin{table}[h]
\centering
\caption{Full variance decomposition of the pooled fANOVA decomposition. Each row groups a class of non-empty subsets $U \subseteq \{0, 1, \ldots, 7\}$ and reports the cumulative importance fraction $\sum_U \mathbb{F}_U$ over that class. The 14 subsets visualized in Figure~\ref{fig:fanova} appear as the second and third rows.}
\label{tab:fanova-budget}
\begin{tabular}{lcc}
\toprule
Subset class                                                  & \# subsets & $\sum_U \mathbb{F}_U$ \\
\midrule
Environment alone, $V_E$                                       & 1   & $0.693$ \\
Hyper-hyperparameter alone, $\sum_k V_k$                       & 7   & $0.027$ \\
Hyper-hyperparameter $\times$ env, $\sum_k V_{k, E}$           & 7   & $0.081$ \\
All other subsets (HH pairwise + higher-order)                 & 241 & $0.199$ \\
\midrule
Total                                                          & 256 & $1.000$ \\
\bottomrule
\end{tabular}
\end{table}

\clearpage
\subsection{Appendix: Incumbent trajectories}
\label{ap:incumbent_trajectories}

\begin{figure}[!ht]
    \centering
    \includegraphics[width=\linewidth]{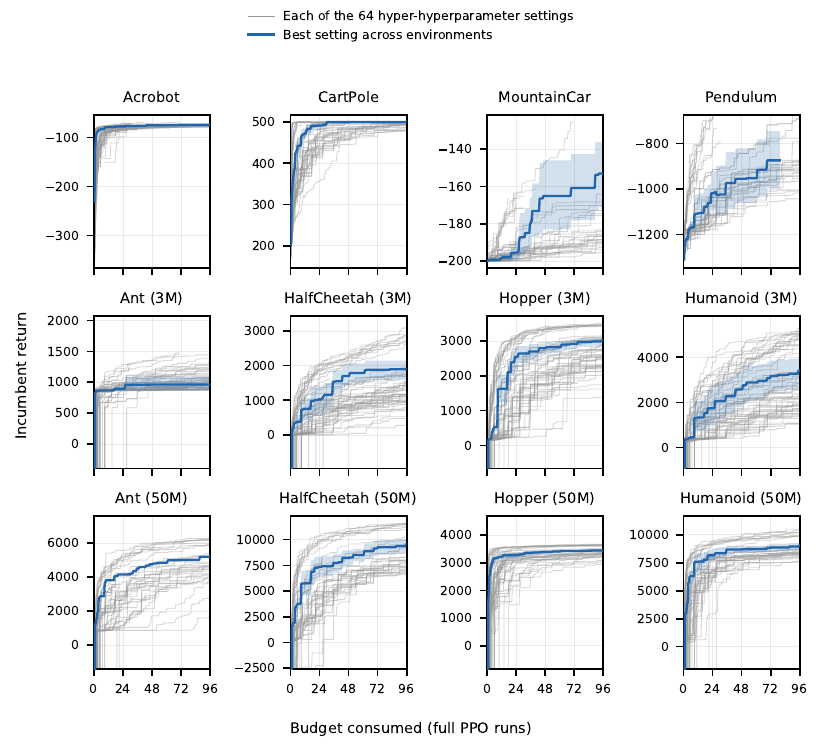}
    \caption{Incumbent trajectories of SMAC tuning PPO. The $y$-axis is the incumbent's return during tuning, its mean return over the run's inner-loop seeds at the fidelity at which it was evaluated. The $x$-axis is the environment steps consumed by all trials and inner-loop seeds so far, divided by $B(e)$. Grey lines are the 64 hyper-hyperparameter settings, each averaged over its 20 SMAC seeds. The blue line and shaded region are the mean and a 95\% bootstrap confidence interval over SMAC seeds  for the setting with the best mean normalized performance across environments. }
    \label{fig:incumbent_trajectories}
\end{figure}

Figure~\ref{fig:incumbent_trajectories} shows how the incumbent of a SMAC run improves as the run spends its tuning budget, for each of the 64 hyper-hyperparameter settings in every environment. The $x$-axis measures the budget consumed in full PPO training runs, counting every trial and inner-loop seed, so a run that spends its whole budget ends at 96. The highlighted setting is the one with the best mean normalized performance across environments.

\clearpage

\newpage
\section*{NeurIPS Paper Checklist}

\begin{enumerate}

\item {\bf Claims}
    \item[] Question: Do the main claims made in the abstract and introduction accurately reflect the paper's contributions and scope?
    \item[] Answer: \answerYes{}
    \item[] Justification: The abstract and introduction state the main empirical findings for SMAC3+Hyperband tuning PPO, namely lower hyper-hyperparameter sensitivity than PPO's hyperparameter sensitivity, lower per-environment tuned performance than random search over PPO's hyperparameters, and a large compute cost. Section~\ref{sec:experiments} supports these findings and also reports where the reduction holds and how it depends on the treatment of divergent runs.
    \item[] Guidelines:
    \begin{itemize}
        \item The answer \answerNA{} means that the abstract and introduction do not include the claims made in the paper.
        \item The abstract and/or introduction should clearly state the claims made, including the contributions made in the paper and important assumptions and limitations. A \answerNo{} or \answerNA{} answer to this question will not be perceived well by the reviewers.
        \item The claims made should match theoretical and experimental results, and reflect how much the results can be expected to generalize to other settings.
        \item It is fine to include aspirational goals as motivation as long as it is clear that these goals are not attained by the paper.
    \end{itemize}

\item {\bf Limitations}
    \item[] Question: Does the paper discuss the limitations of the work performed by the authors?
    \item[] Answer: \answerYes{}
    \item[] Justification: Limitations including the choice of a single AutoRL algorithm (SMAC3+Hyperband), a single inner-loop algorithm (PPO), 64 hyper-hyperparameter configurations in seven dimensions, and the fully observable, mostly dense-reward environment set are discussed in Section~\ref{sec:discussion}.
    \item[] Guidelines:
    \begin{itemize}
        \item The answer \answerNA{} means that the paper has no limitation while the answer \answerNo{} means that the paper has limitations, but those are not discussed in the paper.
        \item The authors are encouraged to create a separate ``Limitations'' section in their paper.
        \item The paper should point out any strong assumptions and how robust the results are to violations of these assumptions (e.g., independence assumptions, noiseless settings, model well-specification, asymptotic approximations only holding locally). The authors should reflect on how these assumptions might be violated in practice and what the implications would be.
        \item The authors should reflect on the scope of the claims made, e.g., if the approach was only tested on a few datasets or with a few runs. In general, empirical results often depend on implicit assumptions, which should be articulated.
        \item The authors should reflect on the factors that influence the performance of the approach. For example, a facial recognition algorithm may perform poorly when image resolution is low or images are taken in low lighting. Or a speech-to-text system might not be used reliably to provide closed captions for online lectures because it fails to handle technical jargon.
        \item The authors should discuss the computational efficiency of the proposed algorithms and how they scale with dataset size.
        \item If applicable, the authors should discuss possible limitations of their approach to address problems of privacy and fairness.
        \item While the authors might fear that complete honesty about limitations might be used by reviewers as grounds for rejection, a worse outcome might be that reviewers discover limitations that aren't acknowledged in the paper. The authors should use their best judgment and recognize that individual actions in favor of transparency play an important role in developing norms that preserve the integrity of the community. Reviewers will be specifically instructed to not penalize honesty concerning limitations.
    \end{itemize}

\item {\bf Theory assumptions and proofs}
    \item[] Question: For each theoretical result, does the paper provide the full set of assumptions and a complete (and correct) proof?
    \item[] Answer: \answerNA{}
    \item[] Justification: The paper does not include theoretical results.
    \item[] Guidelines:
    \begin{itemize}
        \item The answer \answerNA{} means that the paper does not include theoretical results.
        \item All the theorems, formulas, and proofs in the paper should be numbered and cross-referenced.
        \item All assumptions should be clearly stated or referenced in the statement of any theorems.
        \item The proofs can either appear in the main paper or the supplemental material, but if they appear in the supplemental material, the authors are encouraged to provide a short proof sketch to provide intuition.
        \item Inversely, any informal proof provided in the core of the paper should be complemented by formal proofs provided in appendix or supplemental material.
        \item Theorems and Lemmas that the proof relies upon should be properly referenced.
    \end{itemize}

    \item {\bf Experimental result reproducibility}
    \item[] Question: Does the paper fully disclose all the information needed to reproduce the main experimental results of the paper to the extent that it affects the main claims and/or conclusions of the paper (regardless of whether the code and data are provided or not)?
    \item[] Answer: \answerYes{}
    \item[] Justification: The experimental setup, including the inner-loop and outer-loop hyperparameter spaces, the random sampling of configurations, the divergence-handling methodology, the per-environment normalization anchors, and the bootstrap CI procedure, is documented in Section~\ref{sec:setup}, Section~\ref{sec:experiments}, and the appendix.
    \item[] Guidelines:
    \begin{itemize}
        \item The answer \answerNA{} means that the paper does not include experiments.
        \item If the paper includes experiments, a \answerNo{} answer to this question will not be perceived well by the reviewers: Making the paper reproducible is important, regardless of whether the code and data are provided or not.
        \item If the contribution is a dataset and\slash or model, the authors should describe the steps taken to make their results reproducible or verifiable.
        \item Depending on the contribution, reproducibility can be accomplished in various ways. For example, if the contribution is a novel architecture, describing the architecture fully might suffice, or if the contribution is a specific model and empirical evaluation, it may be necessary to either make it possible for others to replicate the model with the same dataset, or provide access to the model. In general. releasing code and data is often one good way to accomplish this, but reproducibility can also be provided via detailed instructions for how to replicate the results, access to a hosted model (e.g., in the case of a large language model), releasing of a model checkpoint, or other means that are appropriate to the research performed.
        \item While NeurIPS does not require releasing code, the conference does require all submissions to provide some reasonable avenue for reproducibility, which may depend on the nature of the contribution. For example
        \begin{enumerate}
            \item If the contribution is primarily a new algorithm, the paper should make it clear how to reproduce that algorithm.
            \item If the contribution is primarily a new model architecture, the paper should describe the architecture clearly and fully.
            \item If the contribution is a new model (e.g., a large language model), then there should either be a way to access this model for reproducing the results or a way to reproduce the model (e.g., with an open-source dataset or instructions for how to construct the dataset).
            \item We recognize that reproducibility may be tricky in some cases, in which case authors are welcome to describe the particular way they provide for reproducibility. In the case of closed-source models, it may be that access to the model is limited in some way (e.g., to registered users), but it should be possible for other researchers to have some path to reproducing or verifying the results.
        \end{enumerate}
    \end{itemize}

\item {\bf Open access to data and code}
    \item[] Question: Does the paper provide open access to the data and code, with sufficient instructions to faithfully reproduce the main experimental results, as described in supplemental material?
    \item[] Answer: \answerYes{}
    \item[] Justification: Our experiments build on the publicly available ARLBench reinforcement learning library, and the experimental setup is fully documented in Section~\ref{sec:setup} and the appendix. The wrapper scripts, configurations, and analysis pipelines specific to this study will be available at \url{https://github.com/jadkins99/hyper-hyperparameters}.
    \item[] Guidelines:
    \begin{itemize}
        \item The answer \answerNA{} means that paper does not include experiments requiring code.
        \item Please see the NeurIPS code and data submission guidelines (\url{https://neurips.cc/public/guides/CodeSubmissionPolicy}) for more details.
        \item While we encourage the release of code and data, we understand that this might not be possible, so \answerNo{} is an acceptable answer. Papers cannot be rejected simply for not including code, unless this is central to the contribution (e.g., for a new open-source benchmark).
        \item The instructions should contain the exact command and environment needed to run to reproduce the results. See the NeurIPS code and data submission guidelines (\url{https://neurips.cc/public/guides/CodeSubmissionPolicy}) for more details.
        \item The authors should provide instructions on data access and preparation, including how to access the raw data, preprocessed data, intermediate data, and generated data, etc.
        \item The authors should provide scripts to reproduce all experimental results for the new proposed method and baselines. If only a subset of experiments are reproducible, they should state which ones are omitted from the script and why.
        \item At submission time, to preserve anonymity, the authors should release anonymized versions (if applicable).
        \item Providing as much information as possible in supplemental material (appended to the paper) is recommended, but including URLs to data and code is permitted.
    \end{itemize}

\item {\bf Experimental setting/details}
    \item[] Question: Does the paper specify all the training and test details (e.g., data splits, hyperparameters, how they were chosen, type of optimizer) necessary to understand the results?
    \item[] Answer: \answerYes{}
    \item[] Justification: Section~\ref{sec:setup} and Appendix~\ref{ap:rl_search_space},~\ref{ap:hyper_hyper_space} specify the inner-loop PPO hyperparameter search space, the seven-dimensional hyper-hyperparameter search space for SMAC+Hyperband, the random sampling of configurations, the divergence-handling methodology, and the held-out test-seed evaluation procedure.
    \item[] Guidelines:
    \begin{itemize}
        \item The answer \answerNA{} means that the paper does not include experiments.
        \item The experimental setting should be presented in the core of the paper to a level of detail that is necessary to appreciate the results and make sense of them.
        \item The full details can be provided either with the code, in appendix, or as supplemental material.
    \end{itemize}

\item {\bf Experiment statistical significance}
    \item[] Question: Does the paper report error bars suitably and correctly defined or other appropriate information about the statistical significance of the experiments?
    \item[] Answer: \answerYes{}
    \item[] Justification: Sensitivity tables (Appendix~\ref{ap:sensitivity_tables}) and sensitivity-plane figures (Figures~\ref{fig:planes_all} and~\ref{fig:planes_subsets}) report bootstrap medians with 95\% bootstrap percentile CIs over 1000 resamples. The incumbent-trajectory figure (Figure~\ref{fig:incumbent_trajectories}) reports 95\% bootstrap percentile CIs of the mean over SMAC seeds. The fANOVA bar chart (Figure~\ref{fig:fanova}) reports bootstrap standard deviations across the 64 trees of the random forest. Methodology and resampling protocol are described where each result is presented.
    \item[] Guidelines:
    \begin{itemize}
        \item The answer \answerNA{} means that the paper does not include experiments.
        \item The authors should answer \answerYes{} if the results are accompanied by error bars, confidence intervals, or statistical significance tests, at least for the experiments that support the main claims of the paper.
        \item The factors of variability that the error bars are capturing should be clearly stated (for example, train/test split, initialization, random drawing of some parameter, or overall run with given experimental conditions).
        \item The method for calculating the error bars should be explained (closed form formula, call to a library function, bootstrap, etc.)
        \item The assumptions made should be given (e.g., Normally distributed errors).
        \item It should be clear whether the error bar is the standard deviation or the standard error of the mean.
        \item It is OK to report 1-sigma error bars, but one should state it. The authors should preferably report a 2-sigma error bar than state that they have a 96\% CI, if the hypothesis of Normality of errors is not verified.
        \item For asymmetric distributions, the authors should be careful not to show in tables or figures symmetric error bars that would yield results that are out of range (e.g., negative error rates).
        \item If error bars are reported in tables or plots, the authors should explain in the text how they were calculated and reference the corresponding figures or tables in the text.
    \end{itemize}

\item {\bf Experiments compute resources}
    \item[] Question: For each experiment, does the paper provide sufficient information on the computer resources (type of compute workers, memory, time of execution) needed to reproduce the experiments?
    \item[] Answer: \answerYes{}
    \item[] Justification: Experiments ran on NVIDIA L40 GPUs. The full sweep comprised approximately 1.5 million PPO training equivalents across 64 hyper-hyperparameter configurations, 12 environments, and 20 SMAC seeds, with each AutoRL run consuming 96 times the compute of a single PPO training (Section~\ref{sec:setup}). Section~\ref{sec:discussion} estimates the total at just under 10 GPU-years.
    \item[] Guidelines:
    \begin{itemize}
        \item The answer \answerNA{} means that the paper does not include experiments.
        \item The paper should indicate the type of compute workers CPU or GPU, internal cluster, or cloud provider, including relevant memory and storage.
        \item The paper should provide the amount of compute required for each of the individual experimental runs as well as estimate the total compute.
        \item The paper should disclose whether the full research project required more compute than the experiments reported in the paper (e.g., preliminary or failed experiments that didn't make it into the paper).
    \end{itemize}

\item {\bf Code of ethics}
    \item[] Question: Does the research conducted in the paper conform, in every respect, with the NeurIPS Code of Ethics \url{https://neurips.cc/public/EthicsGuidelines}?
    \item[] Answer: \answerYes{}
    \item[] Justification: The research conforms with the NeurIPS Code of Ethics. The work is foundational machine learning methodology with no human subjects, no scraped data, and no high-risk model release.
    \item[] Guidelines:
    \begin{itemize}
        \item The answer \answerNA{} means that the authors have not reviewed the NeurIPS Code of Ethics.
        \item If the authors answer \answerNo, they should explain the special circumstances that require a deviation from the Code of Ethics.
        \item The authors should make sure to preserve anonymity (e.g., if there is a special consideration due to laws or regulations in their jurisdiction).
    \end{itemize}

\item {\bf Broader impacts}
    \item[] Question: Does the paper discuss both potential positive societal impacts and negative societal impacts of the work performed?
    \item[] Answer: \answerNA{}
    \item[] Justification: This work focuses exclusively on foundational evaluation methodology for automated reinforcement learning. As a purely empirical study independent of any specific application, it poses no direct or foreseeable societal impacts.
    \item[] Guidelines:
    \begin{itemize}
        \item The answer \answerNA{} means that there is no societal impact of the work performed.
        \item If the authors answer \answerNA{} or \answerNo, they should explain why their work has no societal impact or why the paper does not address societal impact.
        \item Examples of negative societal impacts include potential malicious or unintended uses (e.g., disinformation, generating fake profiles, surveillance), fairness considerations (e.g., deployment of technologies that could make decisions that unfairly impact specific groups), privacy considerations, and security considerations.
        \item The conference expects that many papers will be foundational research and not tied to particular applications, let alone deployments. However, if there is a direct path to any negative applications, the authors should point it out. For example, it is legitimate to point out that an improvement in the quality of generative models could be used to generate Deepfakes for disinformation. On the other hand, it is not needed to point out that a generic algorithm for optimizing neural networks could enable people to train models that generate Deepfakes faster.
        \item The authors should consider possible harms that could arise when the technology is being used as intended and functioning correctly, harms that could arise when the technology is being used as intended but gives incorrect results, and harms following from (intentional or unintentional) misuse of the technology.
        \item If there are negative societal impacts, the authors could also discuss possible mitigation strategies (e.g., gated release of models, providing defenses in addition to attacks, mechanisms for monitoring misuse, mechanisms to monitor how a system learns from feedback over time, improving the efficiency and accessibility of ML).
    \end{itemize}

\item {\bf Safeguards}
    \item[] Question: Does the paper describe safeguards that have been put in place for responsible release of data or models that have a high risk for misuse (e.g., pre-trained language models, image generators, or scraped datasets)?
    \item[] Answer: \answerNA{}
    \item[] Justification: The paper does not release pre-trained models, generative systems, or scraped datasets that pose misuse risks.
    \item[] Guidelines:
    \begin{itemize}
        \item The answer \answerNA{} means that the paper poses no such risks.
        \item Released models that have a high risk for misuse or dual-use should be released with necessary safeguards to allow for controlled use of the model, for example by requiring that users adhere to usage guidelines or restrictions to access the model or implementing safety filters.
        \item Datasets that have been scraped from the Internet could pose safety risks. The authors should describe how they avoided releasing unsafe images.
        \item We recognize that providing effective safeguards is challenging, and many papers do not require this, but we encourage authors to take this into account and make a best faith effort.
    \end{itemize}

\item {\bf Licenses for existing assets}
    \item[] Question: Are the creators or original owners of assets (e.g., code, data, models), used in the paper, properly credited and are the license and terms of use explicitly mentioned and properly respected?
    \item[] Answer: \answerYes{}
    \item[] Justification: All external libraries (ARLBench, Brax, SMAC3, and gymnax) are cited and used under their standard open-source licenses.
    \item[] Guidelines:
    \begin{itemize}
        \item The answer \answerNA{} means that the paper does not use existing assets.
        \item The authors should cite the original paper that produced the code package or dataset.
        \item The authors should state which version of the asset is used and, if possible, include a URL.
        \item The name of the license (e.g., CC-BY 4.0) should be included for each asset.
        \item For scraped data from a particular source (e.g., website), the copyright and terms of service of that source should be provided.
        \item If assets are released, the license, copyright information, and terms of use in the package should be provided. For popular datasets, \url{paperswithcode.com/datasets} has curated licenses for some datasets. Their licensing guide can help determine the license of a dataset.
        \item For existing datasets that are re-packaged, both the original license and the license of the derived asset (if it has changed) should be provided.
        \item If this information is not available online, the authors are encouraged to reach out to the asset's creators.
    \end{itemize}

\item {\bf New assets}
    \item[] Question: Are new assets introduced in the paper well documented and is the documentation provided alongside the assets?
    \item[] Answer: \answerNA{}
    \item[] Justification: The paper does not release new datasets or models.
    \item[] Guidelines:
    \begin{itemize}
        \item The answer \answerNA{} means that the paper does not release new assets.
        \item Researchers should communicate the details of the dataset\slash code\slash model as part of their submissions via structured templates. This includes details about training, license, limitations, etc.
        \item The paper should discuss whether and how consent was obtained from people whose asset is used.
        \item At submission time, remember to anonymize your assets (if applicable). You can either create an anonymized URL or include an anonymized zip file.
    \end{itemize}

\item {\bf Crowdsourcing and research with human subjects}
    \item[] Question: For crowdsourcing experiments and research with human subjects, does the paper include the full text of instructions given to participants and screenshots, if applicable, as well as details about compensation (if any)?
    \item[] Answer: \answerNA{}
    \item[] Justification: The paper does not involve crowdsourcing or research with human subjects.
    \item[] Guidelines:
    \begin{itemize}
        \item The answer \answerNA{} means that the paper does not involve crowdsourcing nor research with human subjects.
        \item Including this information in the supplemental material is fine, but if the main contribution of the paper involves human subjects, then as much detail as possible should be included in the main paper.
        \item According to the NeurIPS Code of Ethics, workers involved in data collection, curation, or other labor should be paid at least the minimum wage in the country of the data collector.
    \end{itemize}

\item {\bf Institutional review board (IRB) approvals or equivalent for research with human subjects}
    \item[] Question: Does the paper describe potential risks incurred by study participants, whether such risks were disclosed to the subjects, and whether Institutional Review Board (IRB) approvals (or an equivalent approval/review based on the requirements of your country or institution) were obtained?
    \item[] Answer: \answerNA{}
    \item[] Justification: The paper does not involve crowdsourcing or research with human subjects.
    \item[] Guidelines:
    \begin{itemize}
        \item The answer \answerNA{} means that the paper does not involve crowdsourcing nor research with human subjects.
        \item Depending on the country in which research is conducted, IRB approval (or equivalent) may be required for any human subjects research. If you obtained IRB approval, you should clearly state this in the paper.
        \item We recognize that the procedures for this may vary significantly between institutions and locations, and we expect authors to adhere to the NeurIPS Code of Ethics and the guidelines for their institution.
        \item For initial submissions, do not include any information that would break anonymity (if applicable), such as the institution conducting the review.
    \end{itemize}

\item {\bf Declaration of LLM usage}
    \item[] Question: Does the paper describe the usage of LLMs if it is an important, original, or non-standard component of the core methods in this research? Note that if the LLM is used only for writing, editing, or formatting purposes and does \emph{not} impact the core methodology, scientific rigor, or originality of the research, declaration is not required.
    \item[] Answer: \answerNA{}
    \item[] Justification: LLMs are not used as a component of the core methods in this research.
    \item[] Guidelines:
    \begin{itemize}
        \item The answer \answerNA{} means that the core method development in this research does not involve LLMs as any important, original, or non-standard components.
        \item Please refer to our LLM policy in the NeurIPS handbook for what should or should not be described.
    \end{itemize}

\end{enumerate}

\end{document}